\documentclass{midl}

\jmlrSuppressPackageChecks
\usepackage{xcolor}
\usepackage[nolist]{acronym}
\usepackage{graphicx}
\usepackage{booktabs}
\usepackage{colortbl}
\usepackage{multirow}
\usepackage{tabularx}
\usepackage{pifont}
\newcolumntype{Y}{>{\centering\arraybackslash}X}
\definecolor{oursbg}{RGB}{252,228,238}
\newcommand{\cmark}{\ding{51}}
\newcommand{\abstep}[1]{\textcolor{gray}{\scriptsize(#1)}}

\begin{acronym}
  \acro{std}{standard deviation}
  \acro{ae}[AE]{autoencoder}
  \acro{cfg}[CFG]{classifier-free guidance}
  \acro{ct}[CT]{Computed Tomography}
  \acro{dm}[DM]{Diffusion Model}
  \acro{ldm}[LDM]{Latent Diffusion Model}
  \acro{lvdm}[LVDM]{Latent Video Diffusion Model}
  \acro{mri}[MRI]{Magnetic Resonance Imaging}
\end{acronym}

\jmlrvolume{-- Under Review}
\jmlryear{2027}
\jmlrworkshop{Full Paper -- MIDL 2027 submission}
\editors{Under Review for MIDL 2027}

\title[MRFlow]{MRFlow: Autoregressive 3D Brain MRI Generation from Radiology Reports}

\midlauthor{\Name{Teodora Spasojević\nametag{$^{1}$}} \orcid{0009-0007-4587-8051} \Email{teodora.spasojevic@fau.de} \AND
\Name{Jiayi Wang\nametag{$^{1}$}} \Email{jiayi.w.wang@fau.de} \AND
\Name{\"Omer Faruk Durug\"ol\nametag{$^{1}$}} \Email{oemer.durugoel@fau.de} \AND
\Name{Mischa Dombrowski\nametag{$^{1}$}} \Email{mischa.dombrowski@fau.de} \AND
\Name{Felix N\"utzel\nametag{$^{1}$}} \Email{felix.nuetzel@fau.de} \AND
\Name{Xiaoliang Wang\nametag{$^{1}$}} \Email{xiaoliang.wang@fau.de} \AND
\Name{Aleksandra Kulbaka\nametag{$^{2}$}} \Email{a.kulbaka24@imperial.ac.uk} \AND
\Name{Sezgin Er\nametag{$^{3,4}$}} \Email{sezgin123er@gmail.com} \AND
\Name{Ibrahim Ethem Hamamci\nametag{$^{3,4}$}} \Email{ethemhamamci@gmail.com} \AND
\Name{Suprosanna Shit\nametag{$^{3}$}} \Email{suprosanna.shit@uzh.ch} \AND
\Name{Utku T\"urkbey\nametag{$^{3,4}$}} \Email{utku.tuerkbey@dqbm.uzh.ch} \AND
\Name{Hadrien Reynaud\nametag{$^{1}$}} \Email{hadrien.reynaud@fau.de} \AND
\Name{Bjoern Menze\nametag{$^{3}$}} \Email{bjoern.menze@uzh.ch} \AND
\Name{Bernhard Kainz\nametag{$^{1,2}$}} \Email{b.kainz@imperial.ac.uk} \AND
\addr $^{1}$ Department of Artificial Intelligence in Biomedical Engineering, Friedrich-Alexander-Universit\"at Erlangen-N\"urnberg, Germany \\
\addr $^{2}$  Department of Computing, Imperial College London, Imperial College London, United Kingdom \\
\addr $^{3}$ Department of Quantitative Biomedicine, University of Zurich, Switzerland
\addr $^{4}$ Forithmus
}

\begin{document}

\maketitle

\begin{abstract}
Collecting and sharing annotated brain MRI is costly and restricted by privacy regulations. Generative models can complement real datasets beyond what conventional augmentation offers, provided they faithfully depict the clinical  findings of each patient. Radiology reports, routinely produced for every examination, describe this content in detail and therefore constitute a natural conditioning signal for generation. Existing report-to-MRI generators, however, synthesize whole volumes in the latent space of 3D autoencoders that compress the slice axis and  lose detail in reconstruction. We present MRFlow, the first slice-wise autoregressive flow-matching model for report-conditioned 3D brain MRI generation. Following the autoregressive paradigm of video generation, MRFlow encodes each slice independently with a 2D autoencoder and generates the series slice by slice. Reports condition the model through token-level cross-attention and a pooled global embedding, while learned class embeddings encode sequence type and acquisition plane. On 1,000 MR-RATE test series, MRFlow reduces FVD$_{16}$ from 138.7 to 101.1 without guidance and to 78.3 with guidance, and FID-2D from 16.15 to 14.12 and 10.55, relative to the best of five report-conditioned baselines. 
The generated series represent report findings and a pathology classifier trained on real data recognizes them with a macro AUROC of 0.791. As a source of training data, MRFlow improves downstream pathology classification nearly twice as much as conventional augmentation when added to real series, and a classifier trained on generated series alone performs on par with one trained on the matching real series. Code and model weights are available at \url{https://github.com/teodoraspasojevic/MRFlow}.
\end{abstract}


\section{Introduction}
\label{sec:introduction}

Deep learning models for medical image analysis depend on large annotated datasets, yet collecting and sharing patient scans is costly and restricted by privacy regulations. Generative models offer a way to complement these datasets. Unlike conventional augmentations, which modify existing scans, generative models can synthesize entirely new volumes consistent with a given clinical description, potentially enriching training data beyond variations of the available examples. Additionally, they have the potential to support digital dataset twins, allowing researchers outside the institutions holding the original scans to work with synthetic counterparts of those collections.

Existing generative models can produce high-fidelity \ac{ct} and \ac{mri} volumes using conditions that describe the patient or acquisition. In brain \ac{mri}, these include age and sex~\cite{brain-ldm}, as well as sequence type and voxel spacing~\cite{nvidia-mr-brain}. Although these conditions specify some properties of the output, they provide limited control over diverse clinical findings. Radiology reports, on the other hand, represent a natural source of richer conditioning through detailed descriptions of findings, anatomical context, and examination characteristics.

Report-conditioned 3D synthesis has advanced substantially in chest \ac{ct}~\cite{generatect,medsyn,text2ct,report2ct,ctflow,cttok}, supported by CT-RATE dataset~\cite{ctrate}. Brain \ac{mri}, however, introduces a different conditioning problem: a study-level report describes an examination containing several series, each with its own sequence type, acquisition plane, and resolution. A generator must therefore combine the report's clinical content with the acquisition characteristics of the requested series. The recent release of MR-RATE dataset~\cite{mrrate} enables development across these settings at scale. NV-Generate-MR-Brain~\cite{nvidia-mr-brain} supports multiple sequence types through acquisition conditioning, while Report2MRI~\cite{report2mri} and WARP-MR~\cite{warpmr}, the leading methods of the VLM3D report-to-\ac{mri} track, additionally incorporate radiology reports.

Although these methods support report-conditioned generation across \ac{mri} acquisitions, their volumetric \acp{ae} compress both the image plane and slice axis, potentially discarding anatomical detail before generation is learned. On MR-RATE, a slice-wise 2D \ac{ae} reconstructs volumes substantially more faithfully than the 3D \acp{ae} of existing report-conditioned \ac{mri} generation methods (\appendixref{app:vae}). A slice-wise representation therefore offers a higher fidelity bound, provided that the dependencies across slices are modeled autoregressively. This bound, however, is not reached by the representation alone and \emph{e.g.}, CTFlow~\cite{ctflow}, trained on MR-RATE with the same 2D \ac{ae}, compresses the report into a single pooled embedding, discarding much of its content.

We propose MRFlow, a report-conditioned autoregressive flow-matching model for multi-sequence, multi-plane 3D brain \ac{mri} generation. As in CTFlow~\cite{ctflow} for CT and EchoFlow~\cite{echoflow} for echocardiography, we encode slices independently with a 2D \ac{ae} and generate volumes block by block using a block-autoregressive video transformer. This formulation avoids slice-axis compression and supports variable-length generation. Following Stable Diffusion 3~\cite{sd3}, we condition generation on the report with report tokens, encoded with NeuroBERT~\cite{neurobert} fine-tuned on MR-RATE and a pooled report embedding added to the timestep embedding, which provides a global summary. To cover sequence types and planes with a single model, we follow MAISI~\cite{maisi} and represent both as learned class embeddings. We control acquisition and report conditioning separately with hierarchical \ac{cfg}~\cite{classifier-free}. Our experiments show that supplementing real training data with MRFlow-generated volumes improves downstream pathology classification more than conventional augmentation, demonstrating MRFlow's value as a source of additional training data. Thus, our contributions are:
\begin{itemize}
    \item We present MRFlow, the first slice-wise autoregressive report-conditioned brain \ac{mri} generation model. MRFlow generates \emph{four sequence types in three acquisition planes} with a single model, supporting variable series lengths without slice-axis compression.
    
    \item We show that MRFlow volumes are useful training data for pathology classification. Adding 4,000 generated volumes to 4,000 real ones raises macro AUROC by 0.030, nearly twice the gain of conventional augmentation, and training on generated volumes alone matches training on real ones.

    \item We combine report tokens and a pooled embedding from an \ac{mri}-adapted language model with acquisition conditioning. Ablations identify report-token conditioning as the largest contributor to improved generation, reducing FVD$_{16}$ from 178.8 to 93.3.

    \item On 1,000 MR-RATE test volumes, MRFlow reduces FVD$_{16}$ by 27\% and 44\% and FID-2D by 13\% and 35\% relative to the strongest baselines, without and with guidance, respectively. The generated scans show the findings specified in their reports and a pathology classifier trained on real data reaches a macro AUROC of 0.791 on generated volumes, against 0.823 on real volumes.
\end{itemize}
\section{Related Work}
\label{sec:related-work}

\paragraph{Generative models for image and video synthesis.}
Recent image and video generation models demonstrate strong capabilities in synthesizing high-fidelity images and videos. \acp{dm} enable high-fidelity generation through an iterative denoising process~\cite{ddpm}, while \acp{ldm} reduce computational costs by operating in a compressed latent space~\cite{ldm}. \acp{lvdm} further adapt the diffusion framework to video sequences \cite{lvdm}. Beyond diffusion-based training, flow matching~\cite{flow-matching} and rectified flow~\cite{rectified-flow} offer alternative training formulations by learning velocity fields that transport noise directly to data. These methods provide a foundation for medical image generation and extending video generation to 3D medical volume domain.

\paragraph{Report-conditioned 3D medical volume generation.} In chest \ac{ct}, both GenerateCT~\cite{generatect} and MedSyn~\cite{medsyn} generate hierarchically, while Text2CT~\cite{text2ct} and Report2CT~\cite{report2ct} use 3D latent diffusion with dedicated report encoders. CTFlow~\cite{ctflow} generates block by block with a flow-matching video transformer. In brain \ac{mri}, cDPM~\cite{cdpm} generates slice by slice without clinical conditioning, while the 3D models CCELLA~\cite{ccella}, Report2MRI~\cite{report2mri} and WARP-MR~\cite{warpmr} condition on reports through pathology classes, adapters for the frozen NV-Generate-MR-Brain~\cite{nvidia-mr-brain}, and report tokens with a pooled embedding, respectively.
\section{Methodology}
\label{sec:methodology}

\begin{figure*}[!t]
  \centering
  \includegraphics[width=\textwidth]{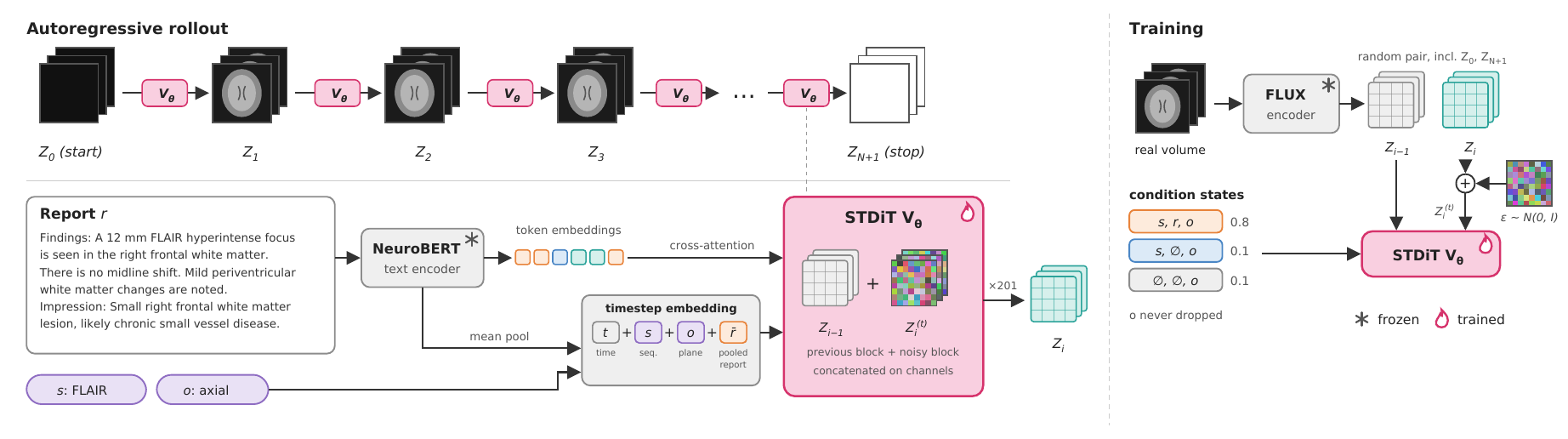}
  \caption{Overview of MRFlow. \textbf{Left:} Starting from the start block $Z_0$, the model $V_\theta$ generates each latent block $Z_i$ from the previous block $Z_{i-1}$ until it emits the stop block $Z_{N+1}$. NeuroBERT report tokens enter through cross-attention, and the pooled report embedding $\bar r$, sequence type $s$ and plane $o$ are added to the timestep embedding. \textbf{Right:} Training on consecutive block pairs from real series, with three condition states for hierarchical guidance.}
  \vspace{-1.5\baselineskip}
  \label{fig:overview}
\end{figure*}

We address the task of generating a 3D brain \ac{mri} series from a radiology report. Let $r$ denote the free-text report of a study, $s \in \{\text{T1w}, \text{T2w}, \text{FLAIR}, \text{SWI}\}$ the \ac{mri} sequence type, and $o \in \{\text{axial}, \text{sagittal}, \text{coronal}\}$ the acquisition plane of the series to generate. An \ac{mri} series $X = (X_1, \dots, X_T) \in \mathbb{R}^{T \times H \times W}$ is a stack of $T$ slices $X_j \in \mathbb{R}^{H \times W}$ in plane $o$, where the number of slices $T$ depends on the extent of the acquisition and varies between series. Our goal is to model the conditional distribution $p(X \mid r, s, o)$ and to sample from it, including the number of slices $T$. Sampling is steered by two \ac{cfg} scales, $w_s$ for the sequence type and $w_r$ for the report (\sectionref{sec:method:other-conditions-cfg}). \figureref{fig:overview} gives an overview of MRFlow.


\subsection{Block-autoregressive generation}
\label{sec:methodology:ar-generation}

Flow matching~\cite{flow-matching,rectified-flow} learns a velocity field that transports samples from a noise distribution to the data distribution. Given a data sample $x_0$ and Gaussian noise $x_1 \sim \mathcal{N}(0, I)$, it defines the straight path between them and its velocity, as in \equationref{eq:velocity}:
\begin{equation}
 \label{eq:velocity}
  x_t = (1-t)\,x_0 + t\,x_1, \qquad u = \frac{\mathrm{d}x_t}{\mathrm{d}t} = x_1 - x_0, \qquad t \in [0, 1],
\end{equation}
and trains a network $V_\theta$ with parameters $\theta$ to predict this velocity, following \equationref{eq:loss}:
\begin{equation}
  \label{eq:loss}
  \mathcal{L} = \mathbb{E}_{t, x_0, x_1}\,\bigl\| V_\theta(x_t, t) - (x_1 - x_0) \bigr\|_2^2 .
\end{equation}
At inference, a sample is obtained by integrating the predicted velocity from $t = 1$ to $t = 0$.

\paragraph{Block-autoregressive flow matching.} Each slice is encoded independently by the frozen 2D FLUX \ac{ae}~\cite{flux} into a latent slice $z_j \in \mathbb{R}^{16 \times 32 \times 32}$, so that the latent series $Z = (z_1, \dots, z_T)$ is not compressed along the slice axis. $Z$ is split into $N = \lceil T / B \rceil$ consecutive blocks $Z_i$ of $B = 16$ latent slices, and the series is generated block by block, each block conditioned on the previous one. Each block $Z_i$ is noised along the path of \equationref{eq:velocity} into $Z_i^{(t)} = (1-t)\,Z_i + t\,\epsilon$, and an STDiT~\cite{stdit} $V_\theta$ learns to predict its velocity from the previous block $Z_{i-1}$ and the conditions $y = (r, s, o)$:
\begin{equation}
  \label{eq:block_loss}
  \mathcal{L} = \mathbb{E}_{i, t, \epsilon}\,\bigl\| V_\theta(Z_i^{(t)}, t, Z_{i-1}, y) - (\epsilon - Z_i) \bigr\|_2^2 .
\end{equation}

\paragraph{Start, stop and sampling.} Like \texttt{<BOS>} and \texttt{<EOS>} tokens, a start block $Z_0$ (latent of an all-black image) and a stop block $Z_{N+1}$ (latent of an all-white image) enclose each training series. Generation starts from $Z_0$ and samples blocks until over 90\% of a block's first latent slice lies within $\delta = 0.1$ of the stop latent, so the model determines the number of slices $T$.

\paragraph{Adaptation to brain MRI.} As MR-RATE is defaced, over half of the coronal FLAIR and T1-weighted training series begin with an entirely blank block, which teaches the model to emit the stop block directly after the start block. We therefore trim leading and trailing blank slices (below 1\% foreground), keeping a minimal blank margin.

\subsection{Report conditioning at two granularities}
\label{sec:methodology:report-conditioning}

Following Stable Diffusion 3~\cite{sd3}, we condition the transformer on the report at two granularities. We concatenate the findings and impression of $r$ into one string and encode it into up to 512 token embeddings, which every transformer layer attends to through cross-attention. In addition, a projection of the mean-pooled report embedding is added to the timestep embedding as a global summary of the report. As the report encoder, we use NeuroBERT~\cite{neurobert}, a RoBERTa-style encoder pretrained on neuroradiology reports, adapted to MR-RATE by masked language modelling on the training-split reports and by a section-matching objective that aligns the mean-pooled embeddings of the findings and impression of the same report. The encoder is frozen during generator training.


\subsection{Acquisition conditioning and hierarchical guidance}
\label{sec:method:other-conditions-cfg}

\paragraph{Acquisition conditioning.} The sequence type $s$ and the acquisition plane $o$ largely determine the appearance and geometry of a series, yet reports describe them only implicitly, if at all. Following the class conditioning of MAISI~\cite{maisi}, we represent both as learned class embeddings and add them to the timestep embedding.

\paragraph{Hierarchical classifier-free guidance.} The sequence type condition $s$ controls the contrast and appearance of a series, while the report $r$ determines the findings shown. We use separate scales for each by extending \ac{cfg} to include two nested conditions, as in InstructPix2Pix~\cite{instructpix2pix}. During training, each example is assigned one of three condition states, \emph{i.e.}, full $(s, r, o)$ with probability $0.8$, sequence-only $(s, \varnothing, o)$ with probability $0.1$, or unconditional $(\varnothing, \varnothing, o)$ with probability $0.1$. Here, $\varnothing$ is a learned null embedding. The plane condition $o$ remains in all three states to fix the output geometry. At sampling, the velocity predictions $V_{s,r}$, $V_s$, and $V_\varnothing$ are combined as in \equationref{eq:cfg}:
\begin{equation}
  \label{eq:cfg}
  \hat V = V_\varnothing + w_s\,(V_s - V_\varnothing) + w_r\,(V_{s,r} - V_s).
\end{equation}
The \ac{cfg} scale $w_s$ controls adherence to the sequence type, and $w_r$ controls adherence to the report. For $w_s = w_r$, \equationref{eq:cfg} reduces to standard \ac{cfg}.

\section{Experiments}
\label{sec:experiments}


\subsection{Experimental setup}
\label{sec:exp:setup}

\paragraph{Dataset.} We use MR-RATE~\cite{mrrate} with its official patient-level splits, keeping T1-weighted, T2-weighted, FLAIR and SWI series in all three planes: 575,187 training, 23,356 validation and 34,442 test series from 82,150/3,342/4,890 studies.

\paragraph{Evaluation protocol.} \ac{cfg} scales of all models are selected on validation data (MRFlow: $w_s = w_r = 3$), as the setting with the lowest FID-2.5D (\appendixref{app:cfg}). We evaluate 1,000 test series, 100 per sequence-plane combination (SWI is acquired only axially in MR-RATE). Generated and real series are mapped to the same 1\,mm plane-first grid, with boundary blank slices removed. Realism is measured by Inception FID-2D~\cite{fid}, RadImageNet FID-2.5D~\cite{radimagenet}, and FVD~\cite{fvd} on 16- and 64-slice clips. HLIP~\cite{hlip} assesses alignment between study reports and their generated series. Sequence-type and pathology classifiers trained on real series assess conditioning fidelity. For downstream utility, we train the pathology classifier (3D ResNet-18) on real and/or generated series and report macro AUROC on 4,879 real test studies.

\paragraph{Implementation details.} We use STDiT with 24 layers, hidden size 1024 and $2 \times 2 \times 2$ patches. NeuroBERT~\cite{neurobert} is fine-tuned on MR-RATE reports. We train MRFlow from random initialization with AdamW (learning rate $2\times10^{-4}$, weight decay $10^{-2}$, 2k warmup steps) at an effective batch size of 2,048 block pairs, in bf16 mixed precision with an exponential moving average of the weights, on 64 NVIDIA H200 GPUs. At inference, each block is sampled with 201 Euler steps in fp32, with a fixed random seed per case.

\paragraph{Baselines.} We compare MRFlow with five report-conditioned generators, spanning different report-conditioning strategies. We use released MR-RATE weights where available (Report2MRI~\cite{report2mri}, WARP-MR~\cite{warpmr}), fine-tune released checkpoints otherwise (Text2CT~\cite{text2ct}), and train models without released weights from scratch (CCELLA~\cite{ccella}). For CTFlow~\cite{ctflow}, we use the stronger from-scratch model of our ablation (\tableref{tab:ablation}). We additionally condition CCELLA, Text2CT and CTFlow on sequence type and plane. NV-Generate-MR-Brain~\cite{nvidia-mr-brain}, conditioned on sequence type only, serves as a report-free reference.


\subsection{Quantitative results}
\label{sec:exp:quantitative-results}


\begin{table}[t]
  \centering
  \caption{Image quality on 1,000 MR-RATE test series, 100 per sequence-plane combination. $\pm$: bootstrap \ac{std} over 1,000 case resamples. cfg denotes the \ac{cfg} scales, $w_s/w_r$ for sequence and report. Best in \textbf{bold}, second best \underline{underlined}.}
  \label{tab:main}
  \footnotesize
  \setlength{\tabcolsep}{3pt}
  \renewcommand{\arraystretch}{1.2}
  \setlength{\aboverulesep}{0pt}\setlength{\belowrulesep}{0pt}
  \begin{tabularx}{\textwidth}{@{} l  Y Y Y Y @{}}
    \toprule
    \textbf{Method} & \textbf{FVD$_{16}$}$\downarrow$ & \textbf{FVD$_{64}$}$\downarrow$ & \textbf{FID-2D}$\downarrow$
    & \textbf{FID-2.5D}$\downarrow$ \\
    \midrule
    NV-Generate-MR-Brain & 282.8 {\scriptsize$\pm$13.5} & 547.0 {\scriptsize$\pm$21.9} & 21.13 {\scriptsize$\pm$0.52} & 0.454 {\scriptsize$\pm$0.015} \\
    \midrule
    WARP-MR, cfg 5  & 229.6 {\scriptsize$\pm$10.4} & 320.4 {\scriptsize$\pm$10.1} & 38.15 {\scriptsize$\pm$0.53} & \textbf{0.120} {\scriptsize$\pm$0.004} \\
    Report2MRI, cfg 10/4 & 194.6 {\scriptsize$\pm$5.5} & 454.5 {\scriptsize$\pm$14.3} & 25.70 {\scriptsize$\pm$0.40} & 0.827 {\scriptsize$\pm$0.032} \\
    Text2CT, cfg 10 & 222.6 {\scriptsize$\pm$10.0} & 353.3 {\scriptsize$\pm$13.2} & 16.15 {\scriptsize$\pm$0.35} & 0.203 {\scriptsize$\pm$0.006} \\
    CCELLA, cfg 4   & 177.8 {\scriptsize$\pm$8.7} & 306.3 {\scriptsize$\pm$12.8} & 22.60 {\scriptsize$\pm$0.71} & 0.395 {\scriptsize$\pm$0.018} \\
    CTFlow, cfg 1/1 & 138.7 {\scriptsize$\pm$7.7} & 168.4 {\scriptsize$\pm$7.7} & 19.93 {\scriptsize$\pm$0.40} & 0.195 {\scriptsize$\pm$0.006} \\
    \midrule
    MRFlow, cfg 1/1 & \underline{101.1} {\scriptsize$\pm$6.4} & \underline{140.9} {\scriptsize$\pm$8.1} & \underline{14.12} {\scriptsize$\pm$0.30} & 0.159 {\scriptsize$\pm$0.005} \\
    \rowcolor{oursbg}
    MRFlow, cfg 3/3 & \textbf{78.3} {\scriptsize$\pm$5.4} & \textbf{102.9} {\scriptsize$\pm$6.1} & \textbf{10.55} {\scriptsize$\pm$0.25} & \underline{0.154} {\scriptsize$\pm$0.006} \\
    \bottomrule
  \end{tabularx}
\end{table}


\begin{table}[t]
  \centering
  \caption{Conditioning fidelity on the same 1,000 test series. Sequence: modality classifier accuracy. Report: HLIP cosine (mean $\pm$ \ac{std} over studies) and study-to-report retrieval AUROC. Findings: macro AUROC across 14 groups from the pathology classifier in \tableref{tab:downstream} trained on all real training series, with 95\% bootstrap CIs. cfg as in \tableref{tab:main}. Best in \textbf{bold}, second best \underline{underlined}.}
  \label{tab:cond}
  \footnotesize
  \setlength{\tabcolsep}{3pt}
  \renewcommand{\arraystretch}{1.2}
  \setlength{\aboverulesep}{0pt}\setlength{\belowrulesep}{0pt}
  \begin{tabularx}{\textwidth}{@{} l  >{\hsize=0.8\hsize}Y  >{\hsize=0.8\hsize}Y >{\hsize=0.8\hsize}Y  >{\hsize=1.6\hsize}Y @{}}
    \toprule
    \multirow{2}{*}{\textbf{Method}} &
    \multicolumn{1}{c}{\textbf{Sequence}} &
    \multicolumn{2}{c}{\textbf{Report}} &
    \multicolumn{1}{c}{\textbf{Findings}} \\
    \cline{2-2}\cline{3-4}\cline{5-5}
    & \textbf{Acc.}$\uparrow$ & \textbf{Cosine}$\uparrow$ & \textbf{AUROC}$\uparrow$
    & \textbf{AUROC}$\uparrow$ \\
    \midrule
    NV-Generate-MR-Brain & 0.899 & 0.195 {\scriptsize$\pm$0.127} & 0.485 & 0.481 {\scriptsize[0.446, 0.504]} \\
    \midrule
    WARP-MR, cfg 5  & 0.981 & 0.223 {\scriptsize$\pm$0.108} & 0.584 & \underline{0.777} {\scriptsize[0.733, 0.815]} \\
    Report2MRI, cfg 10/4 & \textbf{0.999} & 0.201 {\scriptsize$\pm$0.111} & 0.509 & 0.500 {\scriptsize[0.468, 0.528]} \\
    Text2CT, cfg 10 & 0.925 & 0.222 {\scriptsize$\pm$0.113} & 0.577 & 0.775 {\scriptsize[0.731, 0.808]} \\
    CCELLA, cfg 4   & 0.946 & 0.231 {\scriptsize$\pm$0.103} & \underline{0.599} & 0.745 {\scriptsize[0.718, 0.792]} \\
    CTFlow, cfg 1/1 & 0.990 & 0.219 {\scriptsize$\pm$0.121} & 0.534 & 0.684 {\scriptsize[0.652, 0.717]} \\
    \midrule
    MRFlow, cfg 1/1 & \underline{0.991} & \underline{0.233} {\scriptsize$\pm$0.110} & 0.567 & 0.752 {\scriptsize[0.709, 0.781]} \\
    \rowcolor{oursbg}
    MRFlow, cfg 3/3 & \underline{0.991} & \textbf{0.253} {\scriptsize$\pm$0.107} & \textbf{0.626} & \textbf{0.791} {\scriptsize[0.748, 0.829]} \\
    \midrule
    Real series    & 0.996 & 0.248 {\scriptsize$\pm$0.106} & 0.625 & 0.823 {\scriptsize[0.777, 0.853]} \\
    \bottomrule
  \end{tabularx}
\end{table}

\paragraph{Image quality.} \tableref{tab:main} compares MRFlow with the baselines. MRFlow achieves the best image quality on three of the four metrics. With guidance ($w_s = w_r = 3$), it reduces FVD$_{16}$ from 138.7 (CTFlow) to 78.3 and FVD$_{64}$ from 168.4 to 102.9 relative to the strongest baseline, and FID-2D from 16.15 (Text2CT) to 10.55. The lower FVD$_{64}$ shows that MRFlow keeps consecutive slices coherent across block boundaries. Even without guidance ($w_s = w_r = 1$), MRFlow outperforms every baseline on these three metrics. On FID-2.5D, WARP-MR scores best (0.120) and MRFlow second (0.154). This metric also scores slices reformatted into the two non-acquired planes, where seams between generated blocks become visible (\appendixref{app:regimes}).


\paragraph{Conditioning fidelity.} \tableref{tab:cond} evaluates how well generations represent their conditions. All report-conditioned models generate the requested sequence with at least 92.5\% accuracy. On report alignment, guided MRFlow matches the real test series (HLIP cosine 0.253 vs.\ 0.248, AUROC 0.626 vs.\ 0.625). The report-free NV-Generate-MR-Brain stays at chance on both report metrics, confirming the metrics measure report content. On the pathology classifier, guided MRFlow reaches a macro AUROC of 0.791, against 0.823 on real series (per group in \appendixref{app:pathology}). WARP-MR, which also combines report tokens with a pooled embedding, comes closest (0.777) but has about three times higher FVD$_{16}$ and FID-2D, which points to the benefit of slice-wise generation.


\begin{table}[t]
  \centering
  \caption{Pathology classification (14 classes) on 4,879 real test studies. Macro AUROC with 95\% patient-level bootstrap confidence intervals; $\Delta$ is the paired difference to training on 4,000 real series. Best in \textbf{bold}, second best \underline{underlined}.}
  \label{tab:downstream}
  \footnotesize
  \setlength{\tabcolsep}{4pt}
  \renewcommand{\arraystretch}{1.2}
  \setlength{\aboverulesep}{0pt}\setlength{\belowrulesep}{0pt}
  \begin{tabularx}{\textwidth}{@{} l  Y  Y @{}}
    \toprule
    \textbf{Training data} & \textbf{AUROC}$\uparrow$ & \textbf{$\Delta$AUROC}$\uparrow$ \\
    \midrule
    4,000 real                     & 0.701 {\scriptsize[0.689, 0.712]} & -- \\
    4,000 generated (WARP-MR)      & 0.679 {\scriptsize[0.667, 0.691]} & $-0.022$ {\scriptsize[$-0.032$, $-0.012$]} \\
    4,000 generated (MRFlow, ours) & 0.707 {\scriptsize[0.695, 0.718]} & $+0.006$ {\scriptsize[$-0.003$, $+0.017$]} \\
    4,000 real + conventional aug. & 0.717 {\scriptsize[0.707, 0.728]} & $+0.016$ {\scriptsize[$+0.009$, $+0.024$]} \\
    4,000 real + 4,000 generated (WARP-MR) & 0.714 {\scriptsize[0.704, 0.725]} & $+0.014$ {\scriptsize[$+0.006$, $+0.022$]} \\
    \rowcolor{oursbg}
    4,000 real + 4,000 generated (MRFlow, ours) & \textbf{0.731} {\scriptsize[0.720, 0.742]} & $\mathbf{+0.030}$ {\scriptsize[$+0.023$, $+0.040$]} \\
    \midrule
     8,000 real                     & \underline{0.729} {\scriptsize[0.720, 0.739]} & \underline{$+0.029$} {\scriptsize[$+0.021$, $+0.037$]} \\
    69,436 real (upper bound)      & 0.800 {\scriptsize[0.790, 0.809]} & $+0.099$ {\scriptsize[$+0.087$, $+0.112$]} \\
    \bottomrule
  \end{tabularx}
\end{table}

\paragraph{Synthetic data for pathology classification.} We train the classifier on (a) 4,000 real training series, one per patient, (b) 4,000 series generated by MRFlow or WARP-MR from the same reports, sequence types and planes, a number limited by generation cost, (c) the real series with conventional augmentation (random affine and elastic deformations, bias field, gamma and Gaussian noise, all with random left-right flipping), (d) the real and generated series combined, with an equal number of optimization steps, and (e) 8,000 real series. Training on all 69,436 training patients serves as an upper bound. Targets are the 14 official MR-RATE pathology groups of each study. All generated series come from training-split reports, and test patients are disjoint from both generator and classifier training. A classifier trained only on MRFlow series performs on par with one trained on the matching real series (macro AUROC 0.707 vs.\ 0.701; \tableref{tab:downstream}), while WARP-MR series fall below it (0.679). Adding the MRFlow series to the real series improves macro AUROC by 0.030 (95\% CI $[0.023, 0.040]$), about twice the gain of conventional augmentation (0.016) or WARP-MR series (0.014), and matches training on 8,000 real series (0.729; paired difference $-0.002$, 95\% CI $[-0.010, 0.007]$; per group in \appendixref{app:pathology_downstream}).

\paragraph{Memorization.} We test whether MRFlow copies training scans or generates new scans of training patients. Each generated volume is compared with all training scans of the same sequence type and plane (26k--93k scans) using DINOv2 features~\cite{oquab2023dinov2} and NCC to detect copies and LCMem~\cite{dombrowski2026lcmemlatentconsistentimage}, a patient re-identification model, to detect identity. A volume is flagged if its nearest training scan is more similar than for 95\% of never-seen real patients. Of the 1,000 test volumes, LCMem flags 1.3\% and DINOv2 0.1\%, against 3.7-5.1\% for held-out real patients, and none reaches the NCC of a duplicated training scan. Volumes generated from 4,000 training reports are as close to never-seen patients as to training patients, and no closer to their report's source scan than volumes from test reports. Real scans regenerated block-wise, each block conditioned on the real preceding one (\appendixref{app:regimes}), are flagged against their source in 100\% (LCMem) and 72\% (DINOv2) of cases, so copies remain detectable. We thus find no evidence of copying, though LCMem detects only 43\% of new scans of never-seen patients, so rare identity memorization cannot be excluded.




\subsection{Qualitative results}
\label{sec:exp:qualitative-results}

\begin{figure*}[!t]
  \centering
  \includegraphics[width=\textwidth]{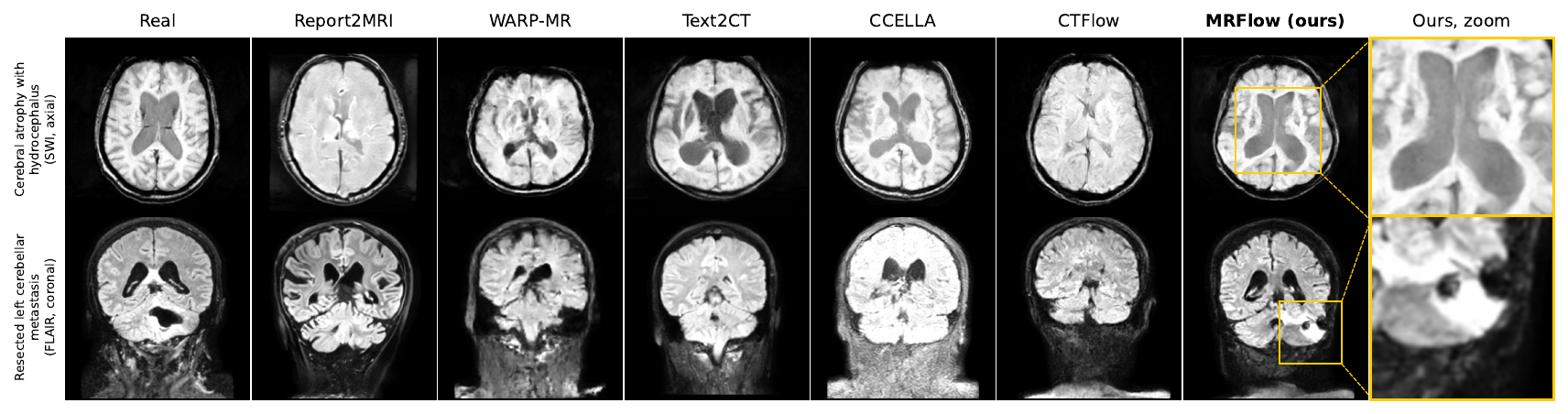}
  \caption{Series generated from two test reports, in the acquisition plane at the same relative slice position for every method. Rows are labeled with the finding stated in the report. Images represent the radiological convention, \emph{i.e.}, the patient's left appears on the image's right. \textbf{Top:} MRFlow generates the enlarged ventricles and widened sulci of atrophy with hydrocephalus, which Report2MRI and CTFlow miss. \textbf{Bottom:} only MRFlow generates a post-operative lesion in the left cerebellar hemisphere.}
  \vspace{-1.5\baselineskip}
  \label{fig:qualitative}
\end{figure*}

\figureref{fig:qualitative} shows series generated from two test reports with visible findings. For a report of cerebral atrophy with hydrocephalus, MRFlow generates enlarged lateral ventricles and widened sulci with sharp cortical detail. Report2MRI and CTFlow generate normal ventricles, and WARP-MR shows only mild enlargement. Text2CT and CCELLA also enlarge the ventricles, but with distorted anatomy and smoothed or noisy texture, respectively. All three methods that show the finding enlarge the ventricles more than in the real series, as the report does not state the severity. The second case, a resected left cerebellar metastasis, shows the largest difference. WARP-MR, Text2CT and CCELLA do not generate a clearly delineated cerebellum at this position, and Report2MRI and CTFlow generate a cerebellum without any lesion. MRFlow generates an anatomically plausible posterior fossa and, in the left cerebellar hemisphere, a dark focus with a hyperintense rim, consistent with a resection cavity surrounded by gliosis, on the same side as in the real series. The lesion is smaller than the real cavity, which is expected, as the report states neither the size of the metastasis nor the extent of the resection. Together, these examples are consistent with the higher pathology AUROC of MRFlow in \tableref{tab:cond}. Further qualitative cases are in \appendixref{app:qualitative-results}.


\subsection{Ablation study}
\label{sec:exp:ablation}


\begin{table}[t]
  \centering
  \caption{Ablation study on the 1,000 test series. The baseline is CTFlow~\cite{ctflow} fine-tuned on our data; each subsequent row changes the configuration relative to the row above (\cmark\ = enabled; Tokens = CLS and token features of the report encoder). All rows are unguided ($w_s = w_r = 1$) except MRFlow ($w_s = w_r = 3$). Blank-slice trimming is introduced together with the HLIP encoder. Alignment = report alignment; HLIP scores marked $^\ast$ are biased, as these models are conditioned on HLIP's own text encoder. Best in \textbf{bold}, second best \underline{underlined}.}
  \label{tab:ablation}
  \footnotesize
  \setlength{\tabcolsep}{2.5pt}
  \renewcommand{\arraystretch}{1.25}
  \setlength{\aboverulesep}{0pt}\setlength{\belowrulesep}{0pt}
  \resizebox{\textwidth}{!}{%
  \begin{tabular}{@{} l c c c c c c c c c c c @{}}
    \toprule
    & \multicolumn{5}{c}{\textbf{Configuration}}
    & \multicolumn{4}{c}{\textbf{Image quality} $\downarrow$}
    & \multicolumn{2}{c}{\textbf{Alignment} $\uparrow$} \\
    \hline
    & \scriptsize\textbf{Scratch} & \scriptsize\textbf{Text enc.} & \scriptsize\textbf{Tokens}
    & \scriptsize\textbf{Trim} & \scriptsize\textbf{CFG}
    & \scriptsize\textbf{FVD$_{16}$} & \scriptsize\textbf{FVD$_{64}$}
    & \scriptsize\textbf{FID-2D} & \scriptsize\textbf{FID-2.5D}
    & \scriptsize\textbf{HLIP} & \scriptsize\textbf{Path.} \\
    \midrule
    Baseline    &        & CXR-BERT  &        &        &        & 171.4 & 203.8 & 21.16 & 0.190 & 0.519 & 0.657 \\
    \abstep{1}  & \cmark & CXR-BERT  &        &        &        & 138.7 & 168.4 & 19.93 & 0.195 & 0.534 & 0.684 \\
    \abstep{2}  & \cmark & HLIP      &        & \cmark &        & 178.8 & 231.6 & 21.49 & 0.196 & 0.531$^\ast$ & 0.708 \\
    \abstep{3}  & \cmark & HLIP      & \cmark & \cmark &        & \underline{93.3} & \underline{136.7} & 14.47 & 0.162 & 0.554$^\ast$ & 0.722 \\
    \abstep{4}  & \cmark & NeuroBERT & \cmark & \cmark &        & 101.1 & 140.9 & \underline{14.12} & \underline{0.159} & \underline{0.567} & \underline{0.752} \\
    \midrule
    \rowcolor{oursbg}
    \textbf{MRFlow} & \cmark & NeuroBERT & \cmark & \cmark & \cmark
      & \textbf{78.3} & \textbf{102.9} & \textbf{10.55} & \textbf{0.154} & \textbf{0.626} & \textbf{0.791} \\
    \bottomrule
  \end{tabular}%
  }
\end{table}

We validate MRFlow in five steps (\tableref{tab:ablation}). (1) Training CTFlow from scratch on MR-RATE rather than fine-tuning its CT checkpoint lowers FVD$_{16}$ from 171.4 to 138.7. (2) We replace CXR-BERT~\cite{cxrbert} with HLIP's text encoder~\cite{hlip}, the only \ac{mri} report encoder we found trained with a dedicated CLS embedding. Pathology AUROC rises from 0.684 to 0.708, but FVD$_{16}$ worsens from 138.7 to 178.8, suggesting limited benefit from domain-specific encoding with pooled conditioning alone. (3) Following Stable Diffusion 3~\cite{sd3}, we condition on both the CLS embedding and full token sequence. FVD$_{16}$ drops from 178.8 to 93.3, the largest improvement, also relative to (1), while pathology AUROC rises to 0.722. (4) Replacing HLIP with NeuroBERT, pretrained on neuroradiology reports and fine-tuned on MR-RATE, further raises pathology AUROC to 0.752 at similar image quality. (5) Guidance $w_s = w_r = 3$ improves every metric. Blank-slice trimming, introduced in step (2), stabilizes generation: without it, 8 of 1,000 series collapse to the stop block at high guidance, versus none with trimming.
\section{Discussion and Conclusion}
\label{sec:conclusion}

We presented MRFlow, a report-conditioned block-autoregressive flow matching model for multi-sequence, multi-plane 3D brain \ac{mri} generation. A single model generates four sequence types in three planes, with the number of slices determined by the model. On MR-RATE, MRFlow achieves the best realism among report-conditioned 3D generators, matches real series in report alignment, and generates findings that a classifier trained on real series recognizes. Adding its series to real training data improves pathology classification more than conventional augmentation. A 2D latent space without slice-axis compression raises the fidelity bound set by the autoencoder, and conditioning on the full report token sequence, rather than a single embedding, is what reaches it.

\paragraph{Limitations.} Blocks are generated in the acquisition plane, so seams between blocks become visible in reformatted planes, which explains why MRFlow lags behind WARP-MR on FID-2.5D, and errors accumulate over the rollout (\appendixref{app:regimes}). Additionally, we evaluate on a single brain dataset, and series of the same study are generated independently, so their consistency is not enforced.

\paragraph{Future work.} Extending MRFlow to other anatomies and datasets would test how far report-conditioned autoregressive generation transfers. We plan to release a synthetic counterpart of MR-RATE generated by MRFlow, to support report-conditioned augmentation and data sharing where real patient scans cannot be shared.

\midlacknowledgments{High-performance computing resources were provided by the Erlangen National High Performance Computing Center (NHR@FAU) at Friedrich-Alexander-Universit\"at Erlangen-N\"urnberg under NHR projects b180dc, y100dc. NHR is funded by federal and Bavarian state authorities. The NHR@FAU hardware is partly funded by the German Research Foundation (DFG; grant 440719683). This project is supported through the Bavarian AI Foundation Model Initiative, funded by the Bavarian State Ministry of Science and the Arts (StMWK). T.S., B.K. are supported by ERC MIA-NORMAL 101083647, 101326871 and DFG 513220538, 512819079, 440719683, CL 552/1-1.}

\bibliography{main}

\begin{thebibliography}{35}
\providecommand{\natexlab}[1]{#1}
\providecommand{\url}[1]{\texttt{#1}}
\expandafter\ifx\csname urlstyle\endcsname\relax
  \providecommand{\doi}[1]{doi: #1}\else
  \providecommand{\doi}{doi: \begingroup \urlstyle{rm}\Url}\fi

\bibitem[Amirrajab et~al.(2025)Amirrajab, Salahuddin, Kuang, Woodruff, and Lambin]{report2ct}
Sina Amirrajab, Zohaib Salahuddin, Sheng Kuang, Henry~C. Woodruff, and Philippe Lambin.
\newblock Radiology report conditional {3D} {CT} generation with multi encoder latent diffusion model, 2025.
\newblock arXiv:2509.14780.

\bibitem[{Black Forest Labs}(2024)]{flux}
{Black Forest Labs}.
\newblock {FLUX}, 2024.
\newblock URL \url{https://github.com/black-forest-labs/flux}.
\newblock Accessed: 23 November 2026.

\bibitem[Blattmann et~al.(2023)Blattmann, Rombach, Ling, Dockhorn, Kim, Fidler, and Kreis]{lvdm}
Andreas Blattmann, Robin Rombach, Huan Ling, Tim Dockhorn, Seung~Wook Kim, Sanja Fidler, and Karsten Kreis.
\newblock Align your latents: High-resolution video synthesis with latent diffusion models.
\newblock In \emph{Proceedings of the IEEE/CVF Conference on Computer Vision and Pattern Recognition (CVPR)}, pages 22563--22575, 2023.
\newblock \doi{10.1109/CVPR52729.2023.02161}.

\bibitem[Boecking et~al.(2022)Boecking, Usuyama, Bannur, Castro, Schwaighofer, Hyland, Wetscherek, Naumann, Nori, Alvarez-Valle, Poon, and Oktay]{cxrbert}
Benedikt Boecking, Naoto Usuyama, Shruthi Bannur, Daniel~C. Castro, Anton Schwaighofer, Stephanie Hyland, Maria Wetscherek, Tristan Naumann, Aditya Nori, Javier Alvarez-Valle, Hoifung Poon, and Ozan Oktay.
\newblock Making the most of text semantics to improve biomedical vision--language processing.
\newblock In \emph{European Conference on Computer Vision (ECCV)}, pages 1--21, 2022.
\newblock \doi{10.1007/978-3-031-20059-5_1}.

\bibitem[Brooks et~al.(2023)Brooks, Holynski, and Efros]{instructpix2pix}
Tim Brooks, Aleksander Holynski, and Alexei~A. Efros.
\newblock {InstructPix2Pix}: Learning to follow image editing instructions.
\newblock In \emph{Proceedings of the IEEE/CVF Conference on Computer Vision and Pattern Recognition (CVPR)}, pages 18392--18402, 2023.
\newblock \doi{10.1109/CVPR52729.2023.01764}.

\bibitem[Dombrowski et~al.(2025)Dombrowski, N{\"u}tzel, and Kainz]{dombrowski2026lcmemlatentconsistentimage}
Mischa Dombrowski, Felix N{\"u}tzel, and Bernhard Kainz.
\newblock {LCMem}: Latent consistent image memorization detection, 2025.
\newblock arXiv:2512.14421.

\bibitem[Esser et~al.(2024)Esser, Kulal, Blattmann, Entezari, M{\"u}ller, Saini, Levi, Lorenz, Sauer, Boesel, Podell, Dockhorn, English, Lacey, Goodwin, Marek, and Rombach]{sd3}
Patrick Esser, Sumith Kulal, Andreas Blattmann, Rahim Entezari, Jonas M{\"u}ller, Harry Saini, Yam Levi, Dominik Lorenz, Axel Sauer, Frederic Boesel, Dustin Podell, Tim Dockhorn, Zion English, Kyle Lacey, Alex Goodwin, Yannik Marek, and Robin Rombach.
\newblock Scaling rectified flow transformers for high-resolution image synthesis.
\newblock In \emph{International Conference on Machine Learning (ICML)}, 2024.

\bibitem[{Forithmus}(2026)]{mrrate}
{Forithmus}.
\newblock {MR-RATE}, 2026.
\newblock URL \url{https://huggingface.co/datasets/Forithmus/MR-RATE}.
\newblock Dataset. Accessed: 23 November 2026.

\bibitem[Grabke et~al.(2026)Grabke, Taati, and Haider]{ccella}
Emerson~P. Grabke, Babak Taati, and Masoom~A. Haider.
\newblock Leveraging clinical text and class conditioning for {3D} prostate {MRI} generation.
\newblock \emph{IEEE Transactions on Biomedical Engineering}, 73\penalty0 (9):\penalty0 3150--3157, 2026.
\newblock \doi{10.1109/TBME.2025.3648426}.

\bibitem[Guo et~al.(2025)Guo, Zhao, Yang, Xu, Nath, Tang, Simon, Belue, Harmon, Turkbey, and Xu]{maisi}
Pengfei Guo, Can Zhao, Dong Yang, Ziyue Xu, Vishwesh Nath, Yucheng Tang, Benjamin Simon, Mason Belue, Stephanie Harmon, Baris Turkbey, and Daguang Xu.
\newblock {MAISI}: Medical {AI} for synthetic imaging.
\newblock In \emph{IEEE/CVF Winter Conference on Applications of Computer Vision (WACV)}, pages 4430--4441, 2025.
\newblock \doi{10.1109/WACV61041.2025.00435}.

\bibitem[Hamamci et~al.(2024)Hamamci, Er, Sekuboyina, Simsar, Tezcan, Simsek, Esirgun, Almas, Dogan, Dasdelen, Prabhakar, Reynaud, Pati, Bluethgen, Ozdemir, and Menze]{generatect}
Ibrahim~Ethem Hamamci, Sezgin Er, Anjany Sekuboyina, Enis Simsar, Alperen Tezcan, Ayse~Gulnihan Simsek, Sevval~Nil Esirgun, Furkan Almas, Irem Dogan, Muhammed~Furkan Dasdelen, Chinmay Prabhakar, Hadrien Reynaud, Sarthak Pati, Christian Bluethgen, Mehmet~Kemal Ozdemir, and Bjoern Menze.
\newblock {GenerateCT}: Text-conditional generation of {3D} chest {CT} volumes.
\newblock In \emph{European Conference on Computer Vision (ECCV)}, pages 126--143, 2024.
\newblock \doi{10.1007/978-3-031-72986-7_8}.

\bibitem[Hamamci et~al.(2026)Hamamci, Er, Wang, Almas, Simsek, Esirgun, Dogan, Durugol, Hou, Shit, Dai, Xu, Reynaud, Dasdelen, Wittmann, Amiranashvili, Simsar, Simsar, Erdemir, Alanbay, Sekuboyina, Lafci, Kaplan, Lu, Polacin, Kainz, Bluethgen, Batmanghelich, Ozdemir, and Menze]{ctrate}
Ibrahim~Ethem Hamamci, Sezgin Er, Chenyu Wang, Furkan Almas, Ayse~Gulnihan Simsek, Sevval~Nil Esirgun, Irem Dogan, Omer~Faruk Durugol, Benjamin Hou, Suprosanna Shit, Weicheng Dai, Murong Xu, Hadrien Reynaud, Muhammed~Furkan Dasdelen, Bastian Wittmann, Tamaz Amiranashvili, Enis Simsar, Mehmet Simsar, Emine~Bensu Erdemir, Abdullah Alanbay, Anjany Sekuboyina, Berkan Lafci, Ahmet Kaplan, Zhiyong Lu, Malgorzata Polacin, Bernhard Kainz, Christian Bluethgen, Kayhan Batmanghelich, Mehmet~Kemal Ozdemir, and Bjoern Menze.
\newblock Generalist foundation models from a multimodal dataset for {3D} computed tomography.
\newblock \emph{Nature Biomedical Engineering}, 10\penalty0 (8):\penalty0 1610--1628, 2026.
\newblock \doi{10.1038/s41551-025-01599-y}.

\bibitem[Heusel et~al.(2017)Heusel, Ramsauer, Unterthiner, Nessler, and Hochreiter]{fid}
Martin Heusel, Hubert Ramsauer, Thomas Unterthiner, Bernhard Nessler, and Sepp Hochreiter.
\newblock {GANs} trained by a two time-scale update rule converge to a local {Nash} equilibrium.
\newblock In \emph{Advances in Neural Information Processing Systems (NeurIPS)}, 2017.

\bibitem[Ho and Salimans(2021)]{classifier-free}
Jonathan Ho and Tim Salimans.
\newblock Classifier-free diffusion guidance.
\newblock In \emph{NeurIPS Workshop on Deep Generative Models and Downstream Applications}, 2021.
\newblock arXiv:2207.12598.

\bibitem[Ho et~al.(2020)Ho, Jain, and Abbeel]{ddpm}
Jonathan Ho, Ajay Jain, and Pieter Abbeel.
\newblock Denoising diffusion probabilistic models.
\newblock In \emph{Advances in Neural Information Processing Systems (NeurIPS)}, 2020.

\bibitem[Lipman et~al.(2023)Lipman, Chen, Ben-Hamu, Nickel, and Le]{flow-matching}
Yaron Lipman, Ricky T.~Q. Chen, Heli Ben-Hamu, Maximilian Nickel, and Matt Le.
\newblock Flow matching for generative modeling.
\newblock In \emph{International Conference on Learning Representations (ICLR)}, 2023.

\bibitem[Liu et~al.(2023)Liu, Gong, and Liu]{rectified-flow}
Xingchao Liu, Chengyue Gong, and Qiang Liu.
\newblock Flow straight and fast: Learning to generate and transfer data with rectified flow.
\newblock In \emph{International Conference on Learning Representations (ICLR)}, 2023.

\bibitem[Mei et~al.(2022)Mei, Liu, Robson, Marinelli, Huang, Doshi, Jacobi, Cao, Link, Yang, Wang, Greenspan, Deyer, Fayad, and Yang]{radimagenet}
Xueyan Mei, Zelong Liu, Philip~M. Robson, Brett Marinelli, Mingqian Huang, Amish Doshi, Adam Jacobi, Chendi Cao, Katherine~E. Link, Thomas Yang, Ying Wang, Hayit Greenspan, Timothy Deyer, Zahi~A. Fayad, and Yang Yang.
\newblock {RadImageNet}: An open radiologic deep learning research dataset for effective transfer learning.
\newblock \emph{Radiology: Artificial Intelligence}, 4\penalty0 (5):\penalty0 e210315, 2022.
\newblock \doi{10.1148/ryai.210315}.

\bibitem[Molino et~al.(2026)Molino, Caruso, Ruffini, Soda, and Guarrasi]{text2ct}
Daniele Molino, Camillo~Maria Caruso, Filippo Ruffini, Paolo Soda, and Valerio Guarrasi.
\newblock From alignment to synthesis: Contrastive volumetric grounding for text-to-{CT} generation.
\newblock In \emph{British Machine Vision Conference (BMVC)}, 2026.
\newblock \doi{10.5244/C.40.98}.

\bibitem[Na et~al.(2026)Na, Park, and Park]{warpmr}
Woojin Na, Hyunjun Park, and Jinah Park.
\newblock {WARP-MR}: Team {CGV} code for the {MICCAI} 2026 {VLM3D} challenge, 2026.
\newblock URL \url{https://github.com/nawooooojin/t2ct_cgv}.
\newblock Code repository. Accessed: 23 November 2026.

\bibitem[{NVIDIA}(2026)]{nvidia-mr-brain}
{NVIDIA}.
\newblock {NV-Generate-MR-Brain}, 2026.
\newblock URL \url{https://huggingface.co/nvidia/NV-Generate-MR-Brain}.
\newblock Accessed: 23 November 2026.

\bibitem[Oquab et~al.(2024)Oquab, Darcet, Moutakanni, Vo, Szafraniec, Khalidov, Fernandez, Haziza, Massa, El-Nouby, et~al.]{oquab2023dinov2}
Maxime Oquab, Timoth{\'e}e Darcet, Th{\'e}o Moutakanni, Huy Vo, Marc Szafraniec, Vasil Khalidov, Pierre Fernandez, Daniel Haziza, Francisco Massa, Alaaeldin El-Nouby, et~al.
\newblock {DINOv2}: Learning robust visual features without supervision.
\newblock \emph{Transactions on Machine Learning Research}, 2024.

\bibitem[Peng et~al.(2023)Peng, Adeli, Bosschieter, Park, Zhao, and Pohl]{cdpm}
Wei Peng, Ehsan Adeli, Tomas Bosschieter, Sang~Hyun Park, Qingyu Zhao, and Kilian~M. Pohl.
\newblock Generating realistic brain {MRIs} via a conditional diffusion probabilistic model.
\newblock In \emph{Medical Image Computing and Computer Assisted Intervention (MICCAI)}, pages 14--24, 2023.
\newblock \doi{10.1007/978-3-031-43993-3_2}.

\bibitem[Pinaya et~al.(2022)Pinaya, Tudosiu, Dafflon, Da~Costa, Fernandez, Nachev, Ourselin, and Cardoso]{brain-ldm}
Walter H.~L. Pinaya, Petru-Daniel Tudosiu, Jessica Dafflon, Pedro~F. Da~Costa, Virginia Fernandez, Parashkev Nachev, Sebastien Ourselin, and M.~Jorge Cardoso.
\newblock Brain imaging generation with latent diffusion models.
\newblock In \emph{Deep Generative Models (DGM4MICCAI 2022)}, pages 117--126, 2022.
\newblock \doi{10.1007/978-3-031-18576-2_12}.

\bibitem[Reynaud et~al.(2025)Reynaud, Gomez, Leeson, Meng, and Kainz]{echoflow}
Hadrien Reynaud, Alberto Gomez, Paul Leeson, Qingjie Meng, and Bernhard Kainz.
\newblock {EchoFlow}: A foundation model for cardiac ultrasound image and video generation, 2025.
\newblock arXiv:2503.22357.

\bibitem[Rombach et~al.(2022)Rombach, Blattmann, Lorenz, Esser, and Ommer]{ldm}
Robin Rombach, Andreas Blattmann, Dominik Lorenz, Patrick Esser, and Bj{\"o}rn Ommer.
\newblock High-resolution image synthesis with latent diffusion models.
\newblock In \emph{Proceedings of the IEEE/CVF Conference on Computer Vision and Pattern Recognition (CVPR)}, pages 10674--10685, 2022.
\newblock \doi{10.1109/CVPR52688.2022.01042}.

\bibitem[Spasojevic et~al.(2026)Spasojevic, Wang, Durug{\"o}l, Hagen, and N{\"u}tzel]{report2mri}
Teodora Spasojevic, Jiayi Wang, {\"O}mer~Faruk Durug{\"o}l, Luca Hagen, and Felix N{\"u}tzel.
\newblock {Report2MRI}: {3D} rectified-flow brain {MRI} generation conditioned on fused radiology-report embeddings from multiple frozen medical text encoders, 2026.
\newblock URL \url{https://github.com/teodoraspasojevic/Report2MRI}.
\newblock Code repository. Accessed: 23 November 2026.

\bibitem[{Team Wan} et~al.(2025){Team Wan}, Wang, Ai, Wen, Mao, et~al.]{wan}
{Team Wan}, Ang Wang, Baole Ai, Bin Wen, Chaojie Mao, et~al.
\newblock Wan: Open and advanced large-scale video generative models, 2025.
\newblock arXiv:2503.20314.

\bibitem[Unterthiner et~al.(2019)Unterthiner, van Steenkiste, Kurach, Marinier, Michalski, and Gelly]{fvd}
Thomas Unterthiner, Sjoerd van Steenkiste, Karol Kurach, Rapha{\"e}l Marinier, Marcin Michalski, and Sylvain Gelly.
\newblock {FVD}: A new metric for video generation.
\newblock In \emph{ICLR Workshop on Deep Generative Models for Highly Structured Data (DeepGenStruct)}, 2019.

\bibitem[Wang et~al.(2025)Wang, Reynaud, Erick, and Kainz]{ctflow}
Jiayi Wang, Hadrien Reynaud, Franciskus~Xaverius Erick, and Bernhard Kainz.
\newblock {CTFlow}: Video-inspired latent flow matching for {3D} {CT} synthesis.
\newblock In \emph{Proceedings of the IEEE/CVF International Conference on Computer Vision Workshops (ICCVW)}, pages 6809--6817, 2025.
\newblock \doi{10.1109/ICCVW69036.2025.00703}.

\bibitem[Wang et~al.(2026)Wang, Reynaud, Dombrowski, Wang, Hamamci, Shit, Er, Menze, and Kainz]{cttok}
Jiayi Wang, Hadrien Reynaud, Mischa Dombrowski, Xiaoliang Wang, Ibrahim~Ethem Hamamci, Suprosanna Shit, Sezgin Er, Bjoern~H. Menze, and Bernhard Kainz.
\newblock {CTTok}: Voxel-abulary for autoregressive {3D} {CT} volume generation with large language models.
\newblock In \emph{Medical Image Computing and Computer Assisted Intervention (MICCAI)}, pages 122--132, 2026.
\newblock \doi{10.1007/978-3-032-38189-7_12}.

\bibitem[Wood et~al.(2026)Wood, Guilhem, Kafiabadi, Al~Busaidi, Dissanayake, Hammam, Mansoor, Townend, Agarwal, Wei, Mazumder, Barker, Sasieni, Ourselin, Cole, Nair, Geetha, Onyekwuluje, Dineen, Dhillon, Costigan, Fatania, Igra, Nichols, Saada, Juette, Barbara, Spohr, Booth, and {MIDI Consortium Group}]{neurobert}
David~A. Wood, Emily Guilhem, Sina Kafiabadi, Ayisha Al~Busaidi, Kishan Dissanayake, Ahmed Hammam, Nina Mansoor, Matthew Townend, Siddharth Agarwal, Yiran Wei, Asif Mazumder, Gareth~J. Barker, Peter Sasieni, S{\'e}bastien Ourselin, James~H. Cole, Nikhil Nair, Anil Geetha, Chike Onyekwuluje, Rob Dineen, Permesh Dhillon, Carolyn Costigan, Kavi Fatania, Mark Igra, Rebecca Nichols, Janak Saada, Arne Juette, Ramona-Rita Barbara, Hilmar Spohr, Thomas~C. Booth, and {MIDI Consortium Group}.
\newblock Self-supervised text-vision alignment for automated brain {MRI} abnormality detection: A multicenter study ({ALIGN} study).
\newblock \emph{Radiology: Artificial Intelligence}, 8\penalty0 (2):\penalty0 e240619, 2026.
\newblock \doi{10.1148/ryai.240619}.

\bibitem[Xu et~al.(2024)Xu, Sun, Peng, Jia, Morrison, Perer, Zandifar, Visweswaran, Eslami, and Batmanghelich]{medsyn}
Yanwu Xu, Li~Sun, Wei Peng, Shuyue Jia, Katelyn Morrison, Adam Perer, Afrooz Zandifar, Shyam Visweswaran, Motahhare Eslami, and Kayhan Batmanghelich.
\newblock {MedSyn}: Text-guided anatomy-aware synthesis of high-fidelity {3-D} {CT} images.
\newblock \emph{IEEE Transactions on Medical Imaging}, 43\penalty0 (10):\penalty0 3648--3660, 2024.
\newblock \doi{10.1109/TMI.2024.3415032}.

\bibitem[Zhao et~al.(2026)Zhao, Lyu, Chowdury, Harake, Kondepudi, Rao, Hou, Lee, and Hollon]{hlip}
Chenhui Zhao, Yiwei Lyu, Asadur Chowdury, Edward Harake, Akhil Kondepudi, Akshay Rao, Xinhai Hou, Honglak Lee, and Todd Hollon.
\newblock Towards scalable language-image pre-training for {3D} medical imaging.
\newblock \emph{Transactions on Machine Learning Research}, 2026.

\bibitem[Zheng et~al.(2024)Zheng, Peng, Yang, Shen, Li, Liu, Zhou, Li, and You]{stdit}
Zangwei Zheng, Xiangyu Peng, Tianji Yang, Chenhui Shen, Shenggui Li, Hongxin Liu, Yukun Zhou, Tianyi Li, and Yang You.
\newblock {Open-Sora}: Democratizing efficient video production for all, 2024.
\newblock arXiv:2412.20404.

\end{thebibliography}

\clearpage
\appendix
\section{Autoencoder reconstruction}
\label{app:vae}

\begin{table}[th]
  \centering
  \caption{Reconstruction of the 1,000 MR-RATE validation series by the autoencoders of MRFlow and the \ac{mri} baselines, at the posterior mean. Compression is given in-plane and along the slice axis. Best in \textbf{bold}, second best underlined.}
  \label{tab:vae}
  \footnotesize
  \setlength{\tabcolsep}{3pt}
  \renewcommand{\arraystretch}{1.2}
  \setlength{\aboverulesep}{0pt}\setlength{\belowrulesep}{0pt}
  \begin{tabularx}{\textwidth}{@{} c c Y Y Y Y Y @{}}
    \toprule
    \multirow{2}{*}{\textbf{Autoencoder}} &
    \multirow{2}{*}{\textbf{Used by}} &
    \multicolumn{2}{c}{\textbf{Compression}} &
    \multicolumn{3}{c}{\textbf{Reconstruction}} \\
    \cline{3-4}\cline{5-7}
    & & \mbox{\scriptsize\textbf{In-plane}} & \mbox{\scriptsize\textbf{Slice axis}}
    & \mbox{\scriptsize\textbf{PSNR}$\uparrow$}
    & {\scriptsize\begin{tabular}[b]{@{}c@{}}\textbf{PSNR}\\\textbf{(brain)}$\uparrow$\end{tabular}}
    & \mbox{\scriptsize\textbf{SSIM}$\uparrow$} \\
    \midrule
    MAISI & \begin{tabular}[t]{@{}c@{}}NV-Generate-MR-Brain\\Report2MRI\\Text2CT\\CCELLA\end{tabular} & $4{\times}4$ & $4{\times}$ & 26.19 & 25.64 & 0.465 \\
    Wan   & WARP-MR        & $8{\times}8$ & $4{\times}$ & \underline{32.07} & \underline{28.40} & \underline{0.949} \\
    \rowcolor{oursbg}
    FLUX  & CTFlow, MRFlow & $8{\times}8$ & $1{\times}$ & \textbf{36.70} & \textbf{33.19} & \textbf{0.982} \\
    \bottomrule
  \end{tabularx}
\end{table}

Every generator is bounded by the reconstruction fidelity of its \ac{ae}. We encode and decode each validation series, resampled to 1\,mm, normalized to $[0, 1]$ and mapped to each \ac{ae}'s native input range, and compare the reconstruction with the input (\tableref{tab:vae}). PSNR (brain) is computed inside the brain mask provided with MR-RATE. The FLUX \ac{ae}~\cite{flux}, applied slice by slice by our model, without compression along the slice axis, reconstructs 4.6\,dB better than the Wan \ac{ae}~\cite{wan} of WARP-MR and 10.5\,dB better than the MAISI \ac{ae}~\cite{maisi} of NV-Generate-MR-Brain and Report2MRI. Without slice-axis compression, FLUX retains about four times as many latent elements as either 3D \ac{ae} - this is the representational advantage that slice-wise generation exploits.

\section{Guidance scales}
\label{app:cfg}

\begin{table}[t]
  \centering
  \caption{Guidance scales of MRFlow on 1,000 MR-RATE validation series, 100 per sequence-plane combination. $w_s/w_r$: \ac{cfg} scales for sequence and report. The reported setting is highlighted. Best in \textbf{bold}, second best \underline{underlined}.}
  \label{tab:cfg}
  \footnotesize
  \setlength{\tabcolsep}{3pt}
  \renewcommand{\arraystretch}{1.2}
  \setlength{\aboverulesep}{0pt}\setlength{\belowrulesep}{0pt}
  \begin{tabularx}{\textwidth}{@{} c Y Y Y Y Y Y @{}}
    \toprule
    \multirow{2}{*}{\textbf{$w_s/w_r$}} &
    \multicolumn{4}{c}{\textbf{Image quality} $\downarrow$} &
    \multicolumn{2}{c}{\textbf{Report alignment} $\uparrow$} \\
    \cline{2-5}\cline{6-7}
    & \textbf{FVD$_{16}$} & \textbf{FVD$_{64}$} & \textbf{FID-2D} & \textbf{FID-2.5D}
    & \textbf{Cosine} & \textbf{AUROC} \\
    \midrule
    1/1   & 103.3 & 142.0 & 14.03 & \underline{0.168} & 0.240 & 0.567 \\
    \rowcolor{oursbg}
    3/3   & 80.4 & 114.9 & 10.83 & \textbf{0.165} & 0.260 & 0.624 \\
    4/4   & 71.6 & 103.0 & 9.43 & 0.170 & 0.263 & 0.630 \\
    4/7   & \textbf{66.3} & \textbf{92.7} & \textbf{7.49} & 0.200 & 0.264 & \underline{0.644} \\
    4/10  & 101.1 & 139.6 & 10.46 & 0.291 & 0.259 & 0.634 \\
    7/4   & 71.6 & 105.5 & 9.21 & 0.185 & 0.266 & 0.636 \\
    7/7   & \underline{70.3} & \underline{99.0} & \underline{7.61} & 0.217 & \textbf{0.269} & \textbf{0.647} \\
    7/10  & 109.8 & 148.9 & 10.96 & 0.315 & 0.261 & 0.640 \\
    10/4  & 72.5 & 111.0 & 9.08 & 0.203 & 0.265 & 0.631 \\
    10/7  & 78.6 & 111.1 & 8.02 & 0.232 & \underline{0.268} & 0.642 \\
    10/10 & 112.0 & 159.6 & 11.40 & 0.327 & 0.261 & 0.640 \\
    \bottomrule
  \end{tabularx}
\end{table}

\tableref{tab:cfg} shows the effect of the two guidance scales on the validation set. Moderate guidance improves FVD and FID-2D, with the best values at unequal scales ($w_s = 4$, $w_r = 7$), while stronger guidance increasingly degrades FID-2.5D. The two scales are not interchangeable: a high report scale degrades FID-2.5D more than a high sequence scale (0.291 at $4/10$ vs.\ 0.203 at $10/4$). We report $w_s = w_r = 3$, the setting with the lowest FID-2.5D, as through-plane consistency is the weakest aspect of block-wise generation (\appendixref{app:regimes}). Higher scales would improve FVD and FID-2D at its expense.

\section{Generation regimes}
\label{app:regimes}

\begin{table}[t]
  \centering
  \caption{Generation regimes of CTFlow~\cite{ctflow}, applied to MRFlow ($w_s = w_r = 1$) on the 1,000 test series. Full: the whole series is generated from the start block. GT-head: the first block is real. Block-wise: every block is conditioned on the real previous block. Best in \textbf{bold}, second best \underline{underlined}.}
  \label{tab:regimes}
  \footnotesize
  \setlength{\tabcolsep}{3pt}
  \renewcommand{\arraystretch}{1.2}
  \setlength{\aboverulesep}{0pt}\setlength{\belowrulesep}{0pt}
  \begin{tabularx}{\textwidth}{@{} l Y Y Y >{\hsize=1.3\hsize}Y >{\hsize=0.9\hsize}Y >{\hsize=1.1\hsize}Y >{\hsize=0.7\hsize}Y @{}}
    \toprule
    \multirow{2}{*}{\textbf{Regime}} &
    \multicolumn{4}{c}{\textbf{Image quality}} &
    \multicolumn{2}{c}{\textbf{Report alignment}} &
    \multirow{2}{*}{\textbf{Seq.}$\uparrow$} \\
    \cline{2-5}\cline{6-7}
    & \mbox{\scriptsize\textbf{FVD$_{16}$}$\downarrow$} & \mbox{\scriptsize\textbf{FVD$_{64}$}$\downarrow$} & \mbox{\scriptsize\textbf{FID-2D}$\downarrow$}
    & \mbox{\scriptsize\textbf{FID-2.5D}$\downarrow$} & \mbox{\scriptsize\textbf{HLIP}$\uparrow$} & \mbox{\scriptsize\textbf{AUROC}$\uparrow$} & \\
    \midrule
    \rowcolor{oursbg}
    Full       & \underline{101.1} & 140.9 & 14.12 & \underline{0.159} & \underline{0.233} & \underline{0.567} & \underline{0.991} \\
    GT-head    & 102.1 & \underline{129.2} & \underline{11.64} & \textbf{0.145} & 0.231 & 0.558 & \textbf{0.997} \\
    Block-wise & \textbf{37.9} & \textbf{73.7} & \textbf{5.93} & 0.277 & \textbf{0.244} & \textbf{0.602} & \textbf{0.997} \\
    \bottomrule
  \end{tabularx}
\end{table}

Following CTFlow~\cite{ctflow}, we compare three generation regimes (\tableref{tab:regimes}). Conditioning every block on the real previous block reduces FVD$_{16}$ from 101.1 to 37.9 and FID-2D from 14.12 to 5.93, which quantifies the error that accumulates over a full autoregressive rollout. A real first block brings little gain, so the gap does not stem from the start of the series. Block-wise generation, however, has the worst FID-2.5D (0.277): independently generated blocks do not join seamlessly, which is visible only in the reformatted planes. Full rollouts also produce realistic series lengths: after blank-slice removal, generated series contain $165.9 \pm 13.9$ slices against $163.1 \pm 15.3$ in the real series, and every rollout terminates well before the 30-block cap (at most 208 slices).

\begin{figure*}[p]
  \centering
  \includegraphics[width=\textwidth]{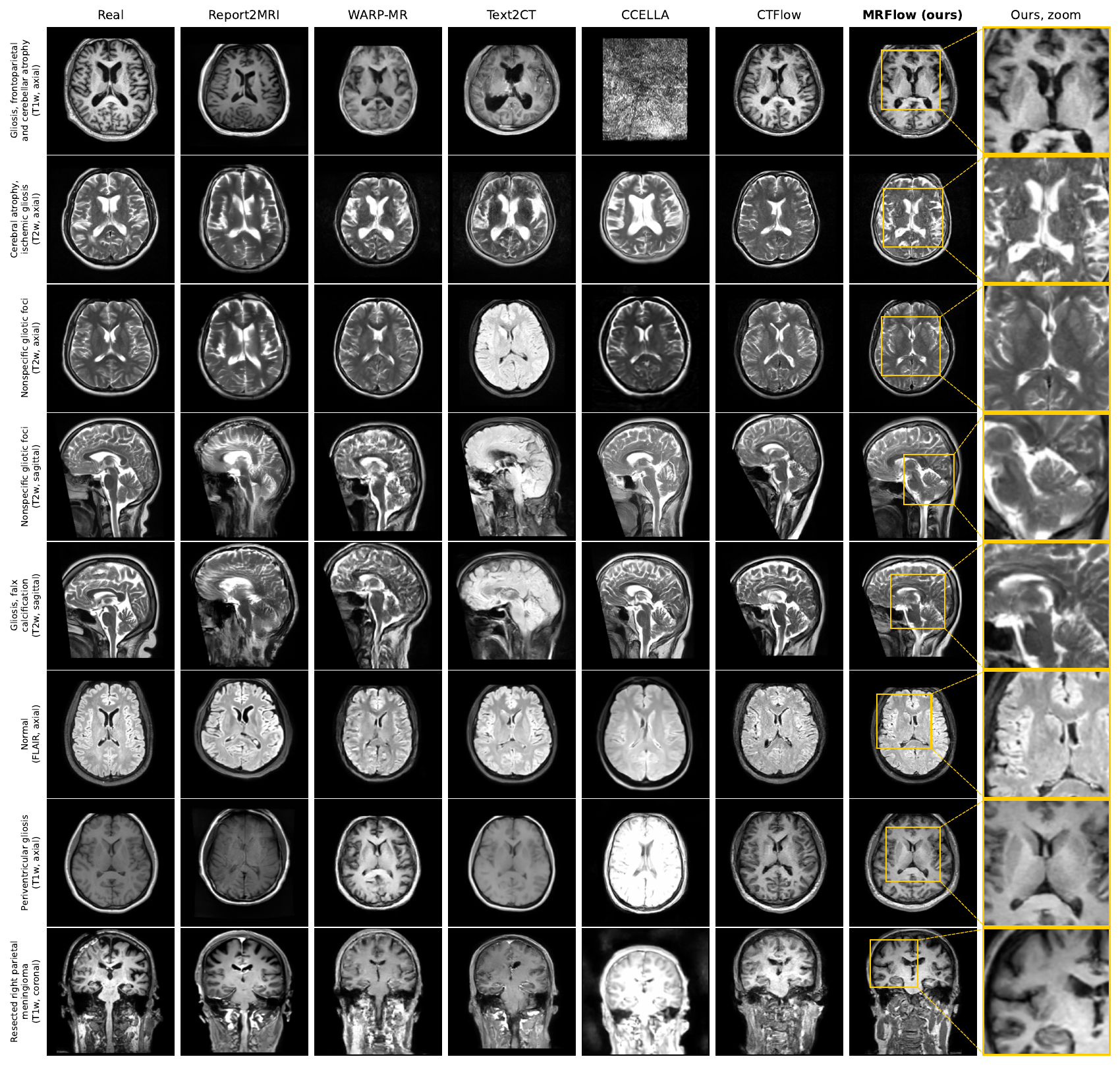}
  \caption{Additional test cases with reported findings or sequences that baselines often confuse, displayed as in \figureref{fig:qualitative}. The last column enlarges the boxed region of the MRFlow series. Rows are labeled with the finding stated in the report and the requested sequence and plane. Images follow the radiological convention.}
  \label{fig:qualitative_a}
\end{figure*}

\begin{figure*}[p]
  \centering
  \includegraphics[width=\textwidth]{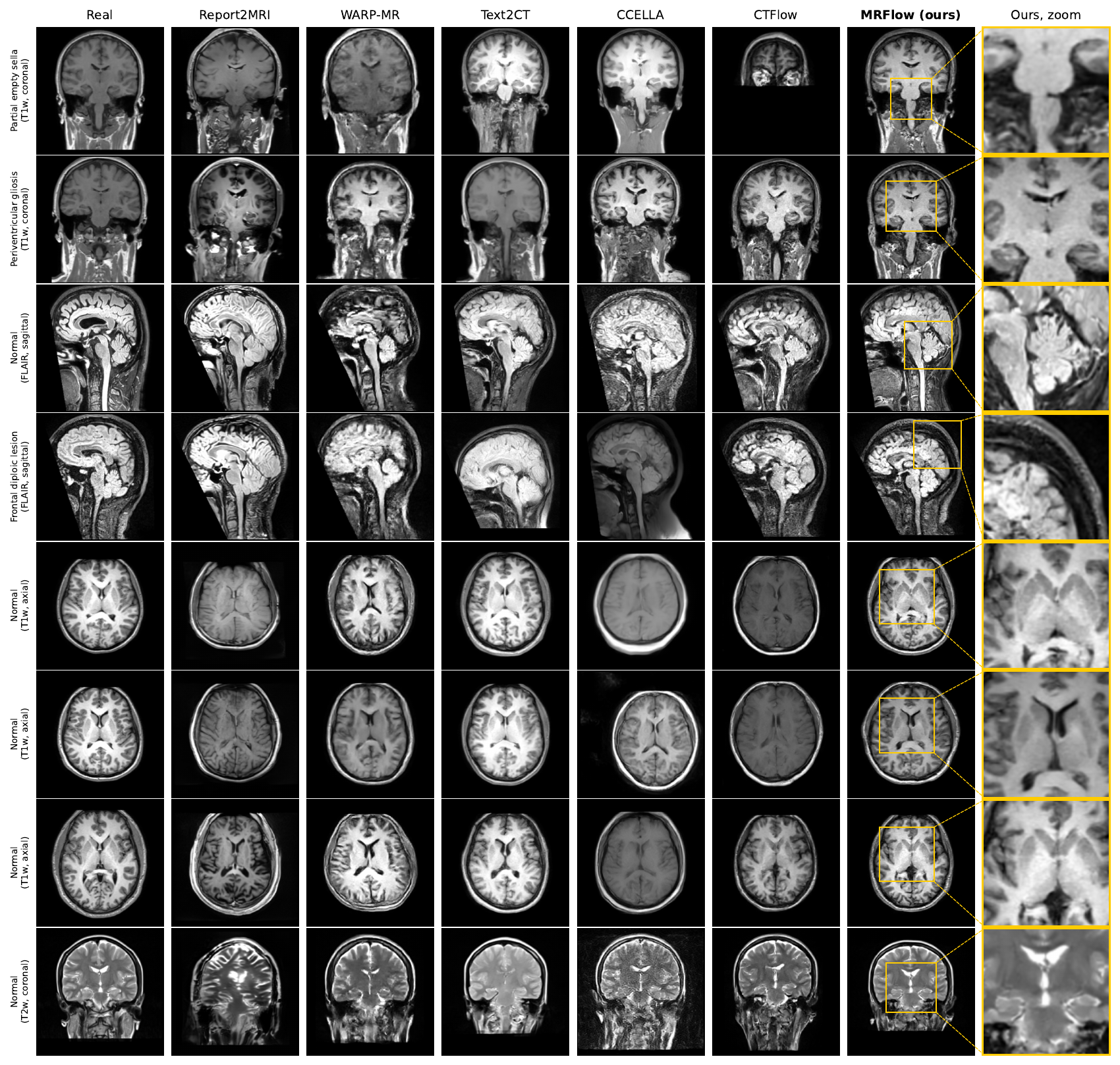}
  \caption{Additional test cases illustrating overall image quality, displayed as in \figureref{fig:qualitative}. The last column enlarges the boxed region of the MRFlow series. Rows are labeled with the finding stated in the report and the requested sequence and plane.}
  \label{fig:qualitative_b}
\end{figure*}

\section{Per-pathology fidelity}
\label{app:pathology}

\begin{table}[t]
  \centering
  \caption{Per-pathology AUROC of the classifier of \tableref{tab:downstream}, trained on all real training series, applied to the 1,000 generated test series against the labels of their reports, for all 14 official MR-RATE groups. CV: cerebrovascular, Neo: neoplastic, ND: neurodegenerative, Sp: spinal, CDev: cystic developmental, Inf: infectious, Infl: inflammatory, Uns: unspecific, Atr: atrophies, CE: contrast-enhancing intracranial, IL: infectious lesions, Ede: edematous, Hem: hemorrhagic, Cyst: cystic lesions. Atr, CE and IL are identical to ND, Neo and Inf by construction. Groups with fewer than 80 positives are in gray; Spinal, with 2 positives, is not interpretable. Best in \textbf{bold}, second best \underline{underlined}, excluding real series.}
  \label{tab:pathology}
  \scriptsize
  \setlength{\tabcolsep}{1pt}
  \renewcommand{\arraystretch}{1.2}
  \setlength{\aboverulesep}{0pt}\setlength{\belowrulesep}{0pt}
  \begin{tabularx}{\textwidth}{@{} l Y Y Y >{\color{gray}}Y Y >{\color{gray}}Y >{\color{gray}}Y Y Y Y >{\color{gray}}Y Y Y >{\color{gray}}Y @{}}
    \toprule
    \textbf{Method} & \textbf{CV} & \textbf{Neo} & \textbf{ND} & \textbf{Sp} & \textbf{CDev} & \textbf{Inf} & \textbf{Infl} & \textbf{Uns} & \textbf{Atr} & \textbf{CE} & \textbf{IL} & \textbf{Ede} & \textbf{Hem} & \textbf{Cyst} \\
    Positives & 125 & 85 & 212 & 2 & 88 & 38 & 20 & 429 & 212 & 85 & 38 & 84 & 94 & 67 \\
    \midrule
    NV-Generate-MR-Brain & .45 & .42 & .50 & .50 & .54 & .51 & .48 & .48 & .50 & .42 & .51 & .46 & .44 & .53 \\
    \midrule
    WARP-MR, cfg 5       & \underline{.85} & .78 & .93 & .79 & .63 & \underline{.71} & \underline{.61} & \underline{.86} & .93 & .78 & \underline{.71} & \underline{.85} & .79 & \underline{.65} \\
    Report2MRI, cfg 10/4 & .49 & .59 & .49 & .46 & .46 & .50 & .59 & .46 & .49 & .59 & .50 & .44 & .48 & .46 \\
    Text2CT, cfg 10      & \underline{.85} & \underline{.80} & .87 & \underline{.94} & \textbf{.66} & .68 & .57 & .81 & .87 & \underline{.80} & .68 & \textbf{.86} & .77 & \textbf{.68} \\
    CCELLA, cfg 4        & .82 & .78 & \underline{.94} & .48 & .64 & \textbf{.72} & \underline{.61} & .80 & \underline{.94} & .78 & \textbf{.72} & .82 & .75 & .64 \\
    CTFlow, cfg 1/1      & .77 & .78 & .77 & .69 & .58 & .60 & .42 & .74 & .77 & .78 & .60 & .73 & .78 & .59 \\
    \midrule
    MRFlow, cfg 1/1      & .82 & \underline{.80} & .90 & \textbf{.95} & .62 & .61 & .50 & .81 & .90 & \underline{.80} & .61 & .80 & \underline{.80} & .60 \\
    \rowcolor{oursbg}
    MRFlow, cfg 3/3      & \textbf{.86} & \textbf{.84} & \textbf{.95} & .79 & \underline{.65} & .69 & \textbf{.65} & \textbf{.87} & \textbf{.95} & \textbf{.84} & .69 & \underline{.85} & \textbf{.82} & .61 \\
    \midrule
    Real series         & .82 & .86 & .96 & .92 & .63 & .85 & .68 & .86 & .96 & .86 & .85 & .82 & .81 & .64 \\
    \bottomrule
  \end{tabularx}
\end{table}

\tableref{tab:pathology} breaks the macro AUROC of \tableref{tab:cond} down by pathology group. Guided MRFlow scores highest among the generators on eight of the 14 groups, including all five with more than 90 positives, and lies on par with the real series on these groups. Guidance raises the AUROC on every group except Spinal, whose two positives make its AUROC unreliable. NV-Generate-MR-Brain stay near chance throughout, which confirms that the classifier responds to report content rather than to image quality alone. MRFlow is weakest on infectious and cystic findings, which are small and low in contrast, although these groups have too few positives for firm conclusions.
Three of the 14 official groups duplicate others by construction (Atr, CE and IL coincide with ND, Neo and Inf). We report all official groups for consistency with MR-RATE. However, when we restrict to the 11 distinct groups, MRFlow ($w_s = w_r = 3$) remains the strongest generator, with a macro AUROC of 0.780 against 0.772 for Text2CT.

\section{Per-pathology downstream classification}
\label{app:pathology_downstream}

\begin{table}[t]
  \centering
  \caption{Per-pathology AUROC of the downstream classifiers of \tableref{tab:downstream} on the 4,879 real test studies. Group abbreviations as in \tableref{tab:pathology}. Positives are counted on the real test studies. Best in \textbf{bold}, second best \underline{underlined}, excluding the upper bound.}
  \label{tab:pathology_downstream}
  \scriptsize
  \setlength{\tabcolsep}{1pt}
  \renewcommand{\arraystretch}{1.2}
  \setlength{\aboverulesep}{0pt}\setlength{\belowrulesep}{0pt}
  \begin{tabularx}{\textwidth}{@{} >{\hsize=2.2\hsize}l *{14}{Y} @{}}
    \toprule
    \textbf{Training data} & \textbf{CV} & \textbf{Neo} & \textbf{ND} & \textbf{Sp} & \textbf{CDev} & \textbf{Inf} & \textbf{Infl} & \textbf{Uns} & \textbf{Atr} & \textbf{CE} & \textbf{IL} & \textbf{Ede} & \textbf{Hem} & \textbf{Cyst} \\
    Positives & 532 & 387 & 936 & 85 & 452 & 233 & 79 & 2069 & 936 & 387 & 233 & 369 & 390 & 419 \\
    \midrule
    4,000 real                     & .76 & .74 & .88 & .63 & .57 & .60 & .59 & .77 & .88 & .74 & .60 & .73 & .74 & .57 \\
    4,000 WARP-MR                  & .74 & .73 & .85 & .61 & .54 & .61 & .47 & .76 & .85 & .73 & .61 & .73 & .72 & .53 \\
    4,000 MRFlow                   & .76 & .77 & .87 & .57 & \underline{.59} & \underline{.62} & .62 & .77 & .87 & .77 & .62 & .74 & .73 & \underline{.59} \\
    4,000 real + conventional aug. & \underline{.78} & .76 & \textbf{.90} & .61 & .56 & \textbf{.63} & \textbf{.67} & \textbf{.79} & \textbf{.90} & .76 & \underline{.63} & \textbf{.76} & .74 & .56 \\
    4,000 real + 4,000 WARP-MR     & \underline{.78} & \underline{.78} & \underline{.89} & .63 & .58 & \textbf{.63} & .55 & \underline{.78} & \underline{.89} & \underline{.78} & \underline{.63} & \textbf{.76} & \underline{.75} & .58 \\
    \rowcolor{oursbg}
    4,000 real + 4,000 MRFlow      & \underline{.78} & \textbf{.79} & \textbf{.90} & \underline{.64} & \textbf{.61} & \textbf{.63} & \underline{.65} & \textbf{.79} & \textbf{.90} & \textbf{.79} & \textbf{.64} & \textbf{.76} & \underline{.75} & \textbf{.61} \\
    \midrule
    8,000 real                     & \textbf{.79} & \textbf{.79} & \textbf{.90} & \textbf{.67} & \textbf{.61} & .60 & \underline{.65} & \textbf{.79} & \textbf{.90} & \textbf{.79} & .60 & \underline{.75} & \textbf{.77} & \textbf{.61} \\
    69,436 real (upper bound)      & .82 & .84 & .92 & .72 & .71 & .82 & .66 & .81 & .92 & .84 & .82 & .78 & .80 & .73 \\
    \bottomrule
  \end{tabularx}
\end{table}

\tableref{tab:pathology_downstream} breaks the macro AUROC of \tableref{tab:downstream} down by pathology group. Adding the generated series to the real series raises the AUROC on all 14 groups and gives the best result among the 4,000-patient setups on 13 of them, seven alone and six tied with conventional augmentation (CV, ND, Inf, Uns, Atr, Ede). Conventional augmentation is best only on the inflammatory group. The largest gains over real series alone occur in the inflammatory ($+0.065$), neoplastic ($+0.042$), infectious ($+0.038$) and cystic groups ($+0.034$ and $+0.035$), and the smallest in the spinal and neurodegenerative groups ($+0.013$ and $+0.014$).
As in (\appendixref{app:pathology}), once restricted to the 11 distinct groups, the ranking of the training setups is unchanged, with a macro AUROC of 0.720 for real and generated series against 0.705 with conventional augmentation.

\section{Additional qualitative results}
\label{app:qualitative-results}

\figureref{fig:qualitative_a,fig:qualitative_b} show further MR-RATE test cases. The most frequent baseline failure is a wrong sequence: Text2CT generates FLAIR-like images for T2-weighted requests, and CCELLA a near-inverted T1-weighted image. CTFlow truncates the head in one coronal T1-weighted series and generates low-contrast images in two axial T1-weighted series, CCELLA generates pure noise in one case and low-contrast images in several others, and Report2MRI distorts the anatomy, most visibly in coronal T2-weighted images. MRFlow generates the requested sequence with sharp anatomy in every row. The enlarged regions show anatomical detail rather than the reported findings, most of which are not visible at this slice: grey-white boundaries and deep grey matter in the axial rows, cerebellar folia in the sagittal rows, and complete midline structures in the coronal T1-weighted rows. MRFlow's limitations are visible as well: it shows the atrophy of the first row only mildly, and for several low-contrast real T1-weighted scans it generates higher grey-white contrast than the real series, as the report does not describe acquisition quality.

\end{document}